\pdfoutput=1
\documentclass[10pt,a4paper]{article}

\usepackage[T1]{fontenc}
\usepackage[utf8]{inputenc}
\usepackage{lmodern}
\usepackage{textcomp}
\usepackage{amsmath,amssymb}
\usepackage{upgreek}
\usepackage[dvipsnames,svgnames,x11names]{xcolor}
\usepackage{graphicx}

\usepackage{microtype}
\usepackage{parskip}
\DeclareUnicodeCharacter{03B2}{\ensuremath{\upbeta}}

\usepackage[a4paper, top=2.2cm, bottom=2.8cm, left=2.5cm, right=1.0cm,
            includemp, marginparwidth=4.2cm, marginparsep=0.6cm,
            footskip=1.2cm]{geometry}

\usepackage{titlesec}
\titleformat{\section}{\normalfont\Large\bfseries}{}{0pt}{}
\titleformat{\subsection}{\normalfont\large\bfseries}{}{0pt}{}
\titleformat{\subsubsection}{\normalfont\bfseries}{}{0pt}{}
\usepackage[font=small, labelfont=bf]{caption}
\providecommand{\tightlist}{%
  \setlength{\itemsep}{0pt}\setlength{\parskip}{0pt}}
\usepackage[round]{natbib}
\usepackage{hyperref}
\usepackage{xurl}
\definecolor{linky}{rgb}{0.0, 0.5, 1.0}
\hypersetup{
  pdftitle={SiNDAE: A Python package for simultaneous training of neural differential-algebraic systems of equations},
  pdfauthor={Nicolas Smits, Laurens Lueg, Victor Alves, Carl D. Laird,
John R. Kitchin, Lorenz T. Biegler},
  pdfkeywords={Python, Nonlinear Programming, Neural DAEs, Dynamic
Optimization, Process systems modeling, Hybrid modeling, Differentiable
Optimization},
  colorlinks=true, linkcolor=linky, citecolor=linky, urlcolor=linky,
  filecolor=linky}
\newcommand*{\doi}[1]{\url{https://doi.org/#1}}

\usepackage{fancyhdr}
\fancyhfoffset[R]{\dimexpr\marginparwidth+\marginparsep\relax}
\fancypagestyle{plain}{} 

\usepackage{authblk}
\usepackage{orcidlink}
\providecommand{\orcidlink}[1]{\href{https://orcid.org/#1}{(ORCID)}}

\title{SiNDAE: A Python package for simultaneous training of neural
differential-algebraic systems of equations}
\author[1]{Nicolas Smits\,\orcidlink{0009-0001-0394-6147}}
\author[1]{Laurens Lueg\,\orcidlink{0000-0002-0696-843X}}
\author[1]{Victor Alves\,\orcidlink{0009-0006-5308-9717}}
\author[1]{Carl D. Laird\,\orcidlink{0000-0001-8430-1561}}
\author[1]{John R. Kitchin\,\orcidlink{0000-0003-2625-9232}}
\author[1]{Lorenz T. Biegler\,\orcidlink{0000-0003-3875-4441}}
\affil[1]{Department of Chemical Engineering, Carnegie Mellon
University, Pittsburgh, Pennsylvania, USA}
\date{Preprint submitted to the \emph{Journal of Open Source
Software} (JOSS)}

\makeatletter
\renewcommand{\@maketitle}{%
  \begin{flushleft}
    {\small\bfseries\color{linky}\@date\par}
    \vspace{1.4em}
    {\LARGE\@title\par}
    \vspace{1.2em}
    {\@author\par}
  \end{flushleft}
  \vspace{0.6em}}
\makeatother

\begin{document}
\maketitle

\marginpar{%
  \begin{flushleft}\small
  \textbf{Software}\par
  \href{https://github.com/Alves-research-group/SiNDAE}{Repository}\par
  \href{https://alves-research-group.github.io/SiNDAE/}{Documentation}\par
  \href{https://pypi.org/project/sindae/}{PyPI package}\par
  \vspace{1mm}\rule{\linewidth}{0.4pt}\par
  \textbf{Version:} 19 November 2026\par
  \vspace{1mm}\rule{\linewidth}{0.4pt}\par
  \textbf{License}\par
  Authors retain copyright and release the work under a Creative Commons
  Attribution 4.0 International License
  (\href{https://creativecommons.org/licenses/by/4.0/}{CC~BY~4.0}).
  \end{flushleft}}

\section{Summary}\label{summary}

\subsection{Problem Statement}\label{problem-statement}

When modeling dynamical systems, first-principles mechanistic, or
constitutive equations are often incomplete or insufficient to capture
the true underlying complexity of the phenomena at play. Depending on
the system, the modeling shortfall could manifest itself as a reaction
rate, growth term, or mass/heat transfer coefficients for example, which
could depend on measured state variables or inputs via a relationship
which is not explicitly modeled. While domain experts may recognize
portions of the missing dynamics, formulating and validating new
governing equations may be slow, or even intractable. Hybrid modeling
resolves these dilemmas by leveraging existing mechanistic knowledge
while selectively embedding data-driven surrogates to improve fitting
and generalization performance. In this way, hybrid models have a
two-fold advantage over data-driven or purely-mechanistic approaches.
Unlike data-driven models, hybrid models can enforce physical invariants
such as mass, energy, or momentum balances into solution routines,
allowing mappings learned from data to remain physically consistent.
Simultaneously, unlike purely-mechanistic models, hybrid models are able
to use valuable experimental data to inform and improve the predictive
capability of dynamical systems. The mechanistic vs.~data-driven trade
off can be tuned to achieve the best performance based on modeling
goals, whether that be simulation, model-based-design of experiments
(MBDoE), embedded surrogate optimization or other decision-making tasks
in the context of engineering
\citep{mahanty2023hybrid, MacchiettoMBDoE2008}.

While the predictive and extrapolative benefits of hybrid modeling are
well-documented across decades of literature
\citep{psichogios1992hybrid, thompson1994modeling, herreraruiz2025hybrid, Narayanan2022Hybrid},
existing open-source software usually trains the so-called hybrid models
via the \emph{sequential} approach, in which the model is simulated
(i.e., integrated forward in time and/or space coordinates) at every
step before the neural network parameters are updated by first-order
optimization methods such as gradient descent. Furthermore, applications
target Ordinary Differential Equation (ODE) systems almost exclusively,
with a few exceptions \citep{drgona2023dadaist} which also solve the
training problem using sequential integration. Comparatively little
tooling addresses hybrid Differential-Algebraic systems of equations
(DAEs), where algebraic constraints must hold alongside differential
dynamics. \texttt{SiNDAE} fills this software gap by training hybrid
models, including DAE systems, with the simultaneous approach for
dynamic optimization problems \citep{Biegler2007}: the model
differential equations are discretized with respect to time and/or
displacement, and the state trajectories and network parameters are
computed together as the solution of a nonlinear program (NLP). This
approach is faster than sequential training for small- to moderate-size
problems and provides a natural framework for hybrid DAEs, and a
decomposition variant extends it to large datasets
\citep{Lueg2026Simultaneous}.

\subsection{Background}\label{background}

In the field of process systems modeling in science and engineering,
paradigms combining data-driven components with purely mechanistic
models have gained traction as promising hybrid improvements on
traditional methods. The milestone approaches published in this area of
research include: Physics Informed Neural Networks (PINNs)
\citep{Raissi2019PINNs}, Neural Ordinary Differential Equations
(commonly known as Neural ODEs) \citep{chen2018neural}, and Universal
Differential Equations (UDEs) \citep{rackauckas2021universal}. Said
hybrid methods have been applied to ODE systems in domains ranging from
bioprocesses \citep{Bangi2022PINNs, Narayanan2022Hybrid}, power systems
\citep{Xiao2023PowerSystems} to wastewater treatment
\citep{Huang2025Wastewater}. However, mature scientific machine learning
frameworks such as \texttt{torchdiffeq} \citep{chen2018neural},
\texttt{DiffEqFlux.jl} \citep{rackauckas2019diffeqflux}, and
\texttt{diffrax} \citep{kidger2022neuralde} rely on sequential
integrate-and-backpropagate mechanisms designed for ODEs.

Recently, work extending hybridization to Differential Algebraic Systems
of Equations (DAEs), so that explicit algebraic constraints are obeyed,
has relied on sequential training or penalty loss functions. These
methods use techniques such as integration and adjoint sensitivities
\citep{kim2021stiff}, stabilization or projection onto the constraint
manifold \citep{white2023stabilized}, operator splitting between the
differential and algebraic subsystems \citep{koch2024operator}, or
penalty terms on the constraint residual \citep{moya2022daepinn}.
Consequently, algebraic constraints are enforced only softly or
approximately. Stabilization methods keep physical invariants only
approximately satisfied during simulation \citep{white2023stabilized},
and penalty formulations enforce the DAE only as soft constraints, whose
accuracy depends on hyperparameters that, chosen poorly, leave the
training of hybrid models ill-conditioned or slow to converge
\citep{moya2022daepinn}. Furthermore, most existing DAE-focused PINN
research aims to learn trajectory solutions of fully specified systems
\citep{moya2022daepinn}, rather than discovering unknown functional
components within constrained systems.

To overcome these issues, Lueg et al. \citep{Lueg2026Simultaneous}
propose two novel training strategies in the context of neural DAEs: the
simultaneous and the decomposition approaches. Both of these tackle
rigorous DAE constraint enforcement, address higher-index hybrid DAE
systems, and scale to many trajectories \citep{Lueg2026Simultaneous}.
The simultaneous approach employs a strategy applied to the dynamic
optimization of purely-mechanistic DAEs, by discretizing the independent
variable (or variables) using direct transcription methods such as
orthogonal collocation, so that the network parameters and the
discretized states and algebraic variables of all trajectories become
the decision variables of a single NLP. Then, this reformulated problem
is solved using a capable nonlinear solver such as \texttt{IPOPT}
\citep{wachter2006ipopt} or \texttt{POUNCE} \citep{kitchin2026pounce}.
This method effectively achieves constraint enforcement and higher-index
system solutions because no simulation is performed during training:
algebraic equations are typical NLP constraints, satisfied at every
collocation point at the solution. However, since the network parameters
couple all trajectories, the NLP grows with the number of parameters and
the amount of training data, which limits the method to moderately sized
systems. To address this limitation, the decomposition approach adapts
training to a bi-level decomposition problem, where neural network
weights are updated via a sensitivity-based stochastic gradient descent
outer loop (Adam), with the sensitivities of the subproblem solutions
obtained by implicit differentiation of their optimality
(Karush--Kuhn--Tucker, KKT) conditions, while interior iterations solve
subproblems parallelized across trajectories. Although the decomposition
approach alternates between solving the subproblems and updating the
weights, it retains rigorous constraint enforcement of the mechanistic
equations, since each subproblem remains a fully discretized NLP, while
scaling to large numbers of training trajectories, if available.

\subsection{SiNDAE}\label{sindae}

\texttt{SiNDAE} implements the simultaneous and decomposition approaches
from \emph{A Simultaneous Approach for Training Neural DAEs} by Lueg et
al. \citep{Lueg2026Simultaneous}, bridging the tooling and functionality
gap by allowing components of DAEs to be learned subject to algebraic
constraints efficiently. The package leverages Pyomo and Pyomo DAE
\citep{bynum2021pyomo, nicholson2018pyomodae} to model the physical
system to be studied and build the underlying nonlinear programs (NLPs)
solved in both approaches. This ensures both rigorous constraint
enforcement and sufficient modeling flexibility for diverse
applications. \texttt{SiNDAE}`s API design is intended to be
user-friendly, mirroring widespread machine learning packages'
architecture, namely scikit-learn's \citep{scikit-learn} and SparkML
\citep{SparkMLlib} estimator oriented design, for example. Similarly,
its installation is intended to be hassle-free by alleviating the need
for external binaries for the linear and nonlinear solvers required,
thus streamlining adoption. Interoperability into complementary machine
learning, modeling, and optimization ecosystems is facilitated through
\texttt{SiNDAE}'s export formats, enabling the dissemination of accurate
hybrid models for use in downstream use-cases. In summary,
\texttt{SiNDAE}'s functionality and design is intended to facilitate the
training of hybrid DAE systems in a user-friendly format, with auxiliary
integrations kept in mind.

\section{Statement of need}\label{statement-of-need}

\subsection{Audience \& Scientific Gap:}\label{audience-scientific-gap}

\texttt{SiNDAE} addresses a critical gap in scientific machine learning
by providing a dedicated framework for modeling and training hybrid DAE
systems effectively using the simultaneous approach \citep{Biegler2007}.
The package targets researchers and practitioners in science and
engineering who have mechanistic DAE models with terms that cannot be
immediately derived from first principles (e.g., complex reaction
kinetics or mass transfer coefficients), along with noisy, incomplete
state measurements. While existing hybrid differential equation packages
train models sequentially and focus almost exclusively in ODEs,
\texttt{SiNDAE} focuses on the more general case of DAEs, and trains
these efficiently allowing users to learn unknown functional components
directly within index-1 and higher-index DAE systems. By enforcing
governing algebraic equations as hard constraints at every
discretization point during both training and inference (as opposed to
soft-constraint methods such as PINNs), \texttt{SiNDAE} ensures that
both unobserved, learned state variables as well the observed ones
remain physically consistent, enabling robust extrapolation to
unmeasured operating regimes, a defining advantage of hybrid modeling
\citep{vonstosch2014hybrid, herreraruiz2025hybrid}.

\subsection{Usability \& Open Access}\label{usability-open-access}

A major barrier to the adoption and open reproduction of hybrid modeling
workflows is the lack of open-source software and the reliance on
proprietary or complex solver installation stacks
\citep{mahanty2023hybrid}. Traditional dynamic optimization workflows
often depend on solvers like \texttt{IPOPT} \citep{wachter2006ipopt},
which although is open-source and free, need to be paired with efficient
sparse linear solvers (e.g., HSL's MA27) that require specialized
licenses and compiled binaries, hindering code sharing and development.
\texttt{SiNDAE} overcomes these challenges by featuring a completely
license-binary-free default installation powered by the \texttt{POUNCE}
\citep{kitchin2026pounce} interior-point solver and the \texttt{FERAL}
\citep{kitchin2026feral} sparse linear solver, both distributed directly
via standard Python wheels. Practitioners can execute the entire
pipeline out of the box, spanning parameter pre-training and
simultaneous/decomposition neural DAE training to model inference, while
retaining optional support for other traditional solver backends.
Furthermore, \texttt{SiNDAE} adopts an estimator-oriented API
architecture modeled after \texttt{scikit-learn}, reducing the learning
curve for ML practitioners. Trained models can be exported to
\texttt{Equinox}, \texttt{ONNX}, \texttt{JSON}, or \texttt{OMLT}
\texttt{NetworkDefinition} objects \citep{ceccon2022omlt}, allowing
identified surrogates to be embedded seamlessly into downstream
optimization and control workflows. Additionally, to enable expedited
hybrid modeling workflows using modern AI coding agents (primarily
Claude Code), a directory called \texttt{sindae-skills} containing an
instruction file and several skill files has been included. When
configured for a coding agent working on a \texttt{SiNDAE} project, the
instruction file guides the user interaction and modeling process
through latex equation rendering and transparency rules, while skill
files provide design decision and implementation best practices.

\subsection{Ecosystem \& Dependencies}\label{ecosystem-dependencies}

\begin{figure}
\centering
\includegraphics[width=1\linewidth,height=\textheight,keepaspectratio,alt={Dependency graph generated with pydeps showing the packages used in SiNDAE}]{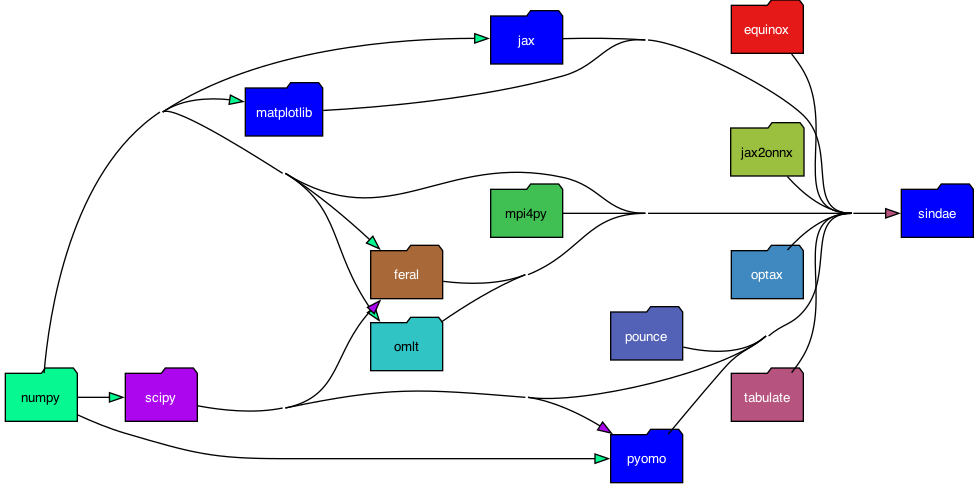}
\caption{Dependency graph generated with pydeps showing the packages
used in \texttt{SiNDAE}\label{fig:fig1}}
\end{figure}

\texttt{SiNDAE} is built upon established scientific Python
infrastructure. Symbolic model construction and Lagrange--Radau
collocation on finite elements are managed via \texttt{Pyomo} and
\texttt{Pyomo.DAE} \citep{bynum2021pyomo, nicholson2018pyomodae}, while
\texttt{Pyomo}'s \texttt{PyNumero} interface exposes the underlying NLP
structures and KKT systems for implicit differentiation. Neural network
architectures, exact higher-order automatic differentiation, and
outer-loop optimization updates are powered by \texttt{JAX}
\citep{jax2018github}, \texttt{Equinox} \citep{kidger2021equinox}, and
\texttt{Optax} \citep{deepmind2020jax}. Fundamental data manipulation,
scientific routines, and visualization are supported by \texttt{NumPy},
\texttt{SciPy}, and \texttt{Matplotlib}. Parallelization of the
decomposition strategy is enabled through the optional use of
\texttt{MPI} for Python \citep{dalcin2005mpi}. Exporting and printing
functionality are handled by the \texttt{jax2onnx} \citep{jax2onnx} and
\texttt{tabulate} \citep{tabulate} packages respectively.
\autoref{fig:fig1} illustrates the resulting dependency architecture.

\section{State of the field}\label{state-of-the-field}

Existing open-source packages and proposed approaches for hybrid
modeling with neural differential equations, such as
\texttt{torchdiffeq} \citep{chen2018neural}, \texttt{DiffEqFlux.jl}
\citep{rackauckas2019diffeqflux}, and \texttt{diffrax}
\citep{kidger2022neuralde}, have their models trained using ODE
integrators, while the DAE-focused approaches in the literature either
still use integrator-based training and/or rely on penalty terms added
to the loss functions during training
\citep{kim2021stiff, white2023stabilized, koch2024operator, moya2022daepinn, drgona2023dadaist}.
On the other hand, tools that implement the simultaneous approach, such
as \texttt{Pyomo.DAE} \citep{nicholson2018pyomodae}, were originally
intended for purely mechanistic/physics-based models. Furthermore,
well-known packages such as the Optimization and Machine Learning
Toolkit (\texttt{OMLT}) \citep{ceccon2022omlt} are focused in embedding
already trained neural networks into \texttt{Pyomo} models for
optimization and decision-making purposes, but it does not focus on the
training step. Since the simultaneous approach replaces an integrator
with a discretized NLP that is solved employing an interior-point
method, it is a different approach compared to the
integrate-and-backpropagate architecture of the previous existing
packages. Therefore, \texttt{SiNDAE} was conceptualized and built on top
of the \texttt{Pyomo} \citep{bynum2021pyomo} ecosystem, facilitating
both the training of embedded neural networks to the discretization
capabilities of \texttt{Pyomo.DAE} and the modeling of physics-based
equations.

\section{Software design}\label{software-design}

The main design decision in \texttt{SiNDAE} is to function on top of an
algebraic modeling language that is free and open-source, i.e.~the
\texttt{Pyomo} ecosystem \citep{bynum2021pyomo}, augmenting a stable and
robust programming package with hybrid modeling capabilities in the
context of scientific machine learning. Furthermore, this design
decision allows \texttt{SiNDAE} to be a package that facilitates not
only the training step of the neural DAEs, but also the joint
representation of both physics-based and machine-learning based
expressions, due to the \texttt{Pyomo} modeling paradigm. Regarding the
training step, \texttt{SiNDAE} offers two approaches that share the same
problem definition and can be switched with a single keyword argument.
First, the simultaneous approach solves the training problem as a
single, monolithic constrained NLP, while providing the interior-point
solver with exact second derivatives. For small to medium-sized hybrid
models with few neural components and not many trajectories, this
approach converges adequately in feasible computational time. However,
as more training trajectories are available and deeper neural networks
may be needed, this approach rapidly becomes challenging from a
computational time perspective, since the size of the underlying NLP
grows with the number of network parameters and trajectories quickly.

Therefore, based on our published recent work
\citep{Lueg2026Simultaneous} we also provide a second training method,
called the decomposition-based approach. It replaces a single large NLP
with smaller per-trajectory ones that can be solved in parallel with
parallel computing, i.e., Message Passing Interface (MPI)
\citep{dalcin2005mpi} in Python, at the cost of an outer gradient-based
loop. Users of \texttt{SiNDAE} can easily switch between both training
methods with a single keyword argument definition without modifying
their model instance.

Regarding the neural network embedment in the large-scale optimization
training problem, software design decisions were also made. We observed
trade-off relationships related to how the neural network is embedded in
the training problem itself. By default, the neural networks can be
written as explicit Pyomo expressions, exposing exact second derivatives
to the solver, while the Pyomo grey-box interface option evaluates the
network in modern ML packages (i.e., JAX) providing only first
derivatives, while employing a quasi-Newton approximation of the
Hessian. This can be slower per iteration but scales adequately to
deeper neural networks. Moreover, since NLP solvers require robust
initial estimates, the \texttt{fit()} pipeline first smooths the
measured data and pre-trains the neural components on the smoothed
trajectories, and uses these results to initialize training. All of
these software design decisions are implemented in a way that a
practitioner does not have to intervene, but advanced users have easy
access to these steps if they desire.

Lastly, \texttt{SiNDAE}'s software stack separates the mechanistic model
representations from the neural network ones. Models are written in
\texttt{Pyomo}, so that the equations are expressed as in conventional
dynamic optimization approaches, while \texttt{JAX} handles the neural
networks and their derivatives. \texttt{PyNumero}
\citep{rodriguez2023pynumero} bridges both by exposing the NLP and
Karush-Kuhn-Tucker (KKT) matrices needed by the decomposition-based
approach. \texttt{POUNCE} and \texttt{FERAL} are used as the default
solvers so that the full pipeline installs from Python wheels without
requiring any extra steps. \texttt{IPOPT} and \texttt{HSL} (formerly the
Harwell Subroutine Library) solvers are available as optional
dependencies if the user has an \texttt{HSL} license.

\section{Vignette}\label{vignette}

\begin{figure}
\centering
\includegraphics[width=1\linewidth,height=\textheight,keepaspectratio,alt={A complete SiNDAE workflow on a two-tank cascade DAE. (a) the physical system, with the inter-tank discharge q\_1 treated as unknown; (b) system definition via a ProblemDefinition subclass; (c) estimator assembly, multi-stage fit, export, and constrained predict execution; (d) recovery of the un-modeled discharge law against the physical truth; (e) physically consistent prediction on holdout initial conditions. }]{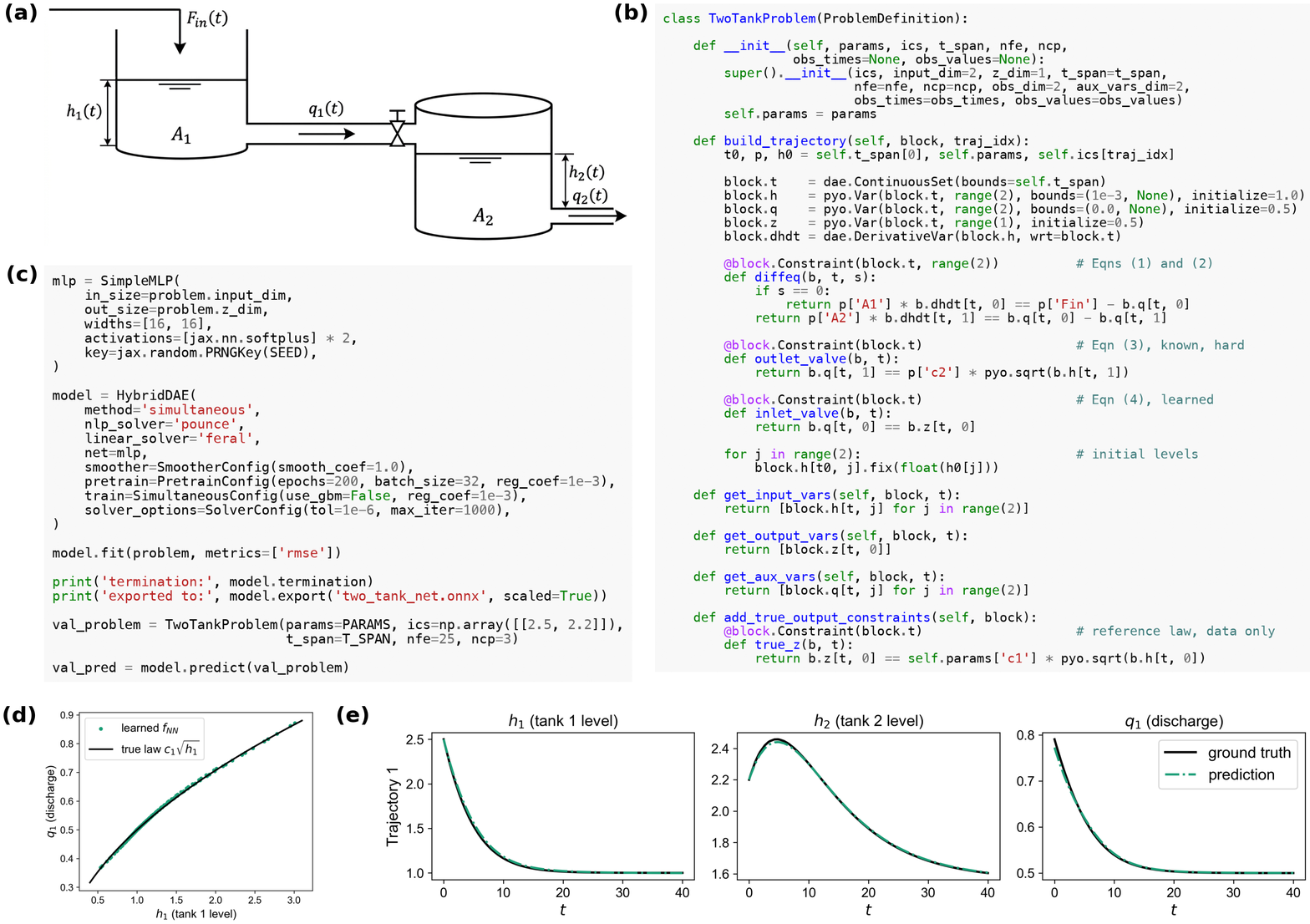}
\caption{A complete \texttt{SiNDAE} workflow on a two-tank cascade DAE.
(a) the physical system, with the inter-tank discharge \(q_1\) treated
as unknown; (b) system definition via a ProblemDefinition subclass; (c)
estimator assembly, multi-stage fit, export, and constrained predict
execution; (d) recovery of the un-modeled discharge law against the
physical truth; (e) physically consistent prediction on holdout initial
conditions. \label{fig:fig2}}
\end{figure}

To illustrate \texttt{SiNDAE}'s core capabilities and user workflow,
consider a classic process engineering system: a two-tank liquid cascade
operating as an index-1 DAE, shown in \autoref{fig:fig2}a. In this
system, liquid levels \(h_1(t)\) and \(h_2(t)\) evolve under a constant
feed rate \(F_{in}\) and inter-tank flows \(q_1(t)\) and \(q_2(t)\):

\[
\begin{aligned}
A_1 \frac{dh_1}{dt} = F_{in} - q_1, \qquad A_2 \frac{dh_2}{dt} = q_1 - q_2, \qquad q_2 = c_2\sqrt{h_2}
\end{aligned}
\]

In practical scenarios, physical relationships are often only partially
known. Here, the outlet relation of the second tank (\(q_2\)) is
explicitly governed by a known valve equation, while the inter-tank
discharge law (\(q_1\)) is unknown and must be learned from noisy,
sparse trajectory data of the liquid levels.

The core philosophy of \texttt{SiNDAE} is to eliminate the mathematical
and software engineering overhead traditional in dynamic optimization.
Rather than requiring users to manually formulate orthogonal collocation
matrices, derive sensitivity relations, or manage complex C++/Fortran
solver dependencies, \texttt{SiNDAE} encapsulates the entire hybrid
training and inference pipeline into a high-level, estimator-oriented
architecture.

To train this hybrid model with \texttt{SiNDAE}, a user only needs to
perform three concise steps:

\begin{enumerate}
\def\labelenumi{\arabic{enumi}.}
\tightlist
\item
  \textbf{Define the Physics:} Subclass \texttt{ProblemDefinition} to
  specify the mechanistic DAE in \texttt{Pyomo} format and designate
  which variables enter and exit the neural surrogate
  (\autoref{fig:fig2}b).
\item
  \textbf{Configure and Fit:} Assemble the multi-stage training pipeline
  by pairing the problem with stage configuration objects. Calling
  \texttt{fit()} automatically handles data smoothing, supervised
  network pre-training, and training with the simultaneous approach
  (\autoref{fig:fig2}c). Users can seamlessly swap between the
  simultaneous and decomposition algorithms or customize neural
  architectures via \texttt{SiNDAE}'s grey-box interface.
\item
  \textbf{Predict and Export:} Call \texttt{predict()} on the fitted
  estimator to evaluate new initial conditions or operating regimes
  (\autoref{fig:fig2}c). Because \texttt{predict()} solves the
  discretized hybrid DAE with the trained network fixed, all predicted
  trajectories satisfy hard algebraic constraints at every collocation
  point.
\end{enumerate}

As shown in \autoref{fig:fig2}d, although the neural network
\(f_{NN}(h_1, h_2; \theta)\) receives no prior structural information,
its learned response collapses onto the true physics
(\(c_1\sqrt{h_1}\)). Furthermore, predictions under unseen initial
charges track reference trajectories (\autoref{fig:fig2}e). Once
identified, the trained hybrid model can be directly exported to
\texttt{ONNX}, \texttt{Equinox}, or \texttt{OMLT} formats for use in
downstream surrogate optimization and control tasks.

\section{Research impact statement}\label{research-impact-statement}

\texttt{SiNDAE} implements in a straightforward interface, the training
methods introduced in our recent work by Lueg et al.
\citep{Lueg2026Simultaneous}, published in \emph{Computational
Optimization and Applications}. \texttt{SiNDAE} started from the
research code used in that work. The package is released on PyPI, tested
through continuous integration, and documented with worked examples that
include the case-studies from our published work previously mentioned.

SiNDAE has also been used in ongoing research presented at conferences
and is being used in internally funded projects by our research teams.
Presentations include the decomposition approach for scalable training
of hybrid models \citep{Lueg2026AIChEDecomposition} and a multiscale
hybrid model for predicting monoclonal antibody glycosylation in
mammalian cell cultures \citep{Alves2026AIChEGlycosylation}, both
presented at the 2026 AIChE Annual Meeting.

\section{Availability}\label{availability}

\texttt{SiNDAE} is available on
\href{https://pypi.org/project/sindae/}{PyPI} and has its source code
hosted on \href{https://github.com/Alves-research-group/SiNDAE}{GitHub}.
The documentation contains thorough
\href{https://alves-research-group.github.io/SiNDAE/index-1/}{descriptions
of the API and functionality}, as well as
\href{https://alves-research-group.github.io/SiNDAE/hybrid-dae-overview/}{theoretical}
grounding for both the
\href{https://alves-research-group.github.io/SiNDAE/simultaneous-solver/}{simultaneous}
and the
\href{https://alves-research-group.github.io/SiNDAE/decomposition-solver/}{decomposition}
methods available,
\href{https://alves-research-group.github.io/SiNDAE/hybrid-dae/}{instructions}
on how to configure a hybrid DAE system, as well as a
\href{https://alves-research-group.github.io/SiNDAE/index-2/}{gallery of
examples}.

The authors aim to supply both proper documentation to the users in the
open-source software community and provide sufficient grounding in
theory to enable them to design, implement, and distribute hybrid DAE
models for their use-case.

\section{AI Usage Disclosure}\label{ai-usage-disclosure}

AI Coding assistants, primarily Claude Code, were used during the
development of \texttt{SiNDAE}. Their role was confined to restructuring
the original research code of \citep{Lueg2026Simultaneous} into an
installable package, migrating the solver backends, writing tests,
configuring documentation, and debugging. The numerical methods, the
problem formulations, and the validation criteria are the authors' own.
Claude was also used to help review the grammar, wording, and
terminology of this manuscript and to suggest its restructuring to
follow JOSS required guidelines and sections. All AI-assisted text was
reviewed and revised by the authors. AI-assisted code was verified by
the authors and through the package's automated test suite.

\section{Acknowledgements}\label{acknowledgements}

The authors gratefully acknowledge the support from the
\href{https://capd.cheme.cmu.edu}{Center for Advanced Process
Decision-making (CAPD)} in the Department of Chemical Engineering at
Carnegie Mellon University

\bibliographystyle{plainnat}
\bibliography{references}

@article{Lueg2026Simultaneous,
author={Lueg, Laurens R.
and Alves, Victor
and Schicksnus, Daniel
and Kitchin, John R.
and Laird, Carl D.
and Biegler, Lorenz T.},
title={A simultaneous approach for training neural differential-algebraic systems of equations},
journal={Computational Optimization and Applications},
year={2026},
month=aug,
day={17},
issn={1573-2894},
doi={10.1007/s10589-026-00823-y},
url={https://doi.org/10.1007/s10589-026-00823-y}
}

@article{chen2018neural,
  title   = {Neural ordinary differential equations},
  author  = {Chen, Ricky T. Q. and Rubanova, Yulia and Bettencourt, Jesse and Duvenaud, David},
  journal = {Advances in Neural Information Processing Systems},
  volume  = {31},
  year    = {2018},
  doi     = {10.48550/arXiv.1806.07366}
}

@article{rackauckas2021universal,
  title   = {Universal differential equations for scientific machine learning},
  author  = {Rackauckas, Christopher and Ma, Yingbo and Martensen, Julius and Warner, Collin and Zubov, Kirill and Supekar, Rohit and Skinner, Dominic and Ramadhan, Ali and Edelman, Alan},
  journal = {arXiv preprint arXiv:2001.04385},
  year    = {2021},
  doi     = {10.48550/arXiv.2001.04385}
}

@article{wachter2006ipopt,
  title   = {On the implementation of an interior-point filter line-search algorithm for large-scale nonlinear programming},
  author  = {W{\"a}chter, Andreas and Biegler, Lorenz T},
  journal = {Mathematical Programming},
  volume  = {106},
  number  = {1},
  pages   = {25--57},
  year    = {2006},
  doi     = {10.1007/s10107-004-0559-y}
}

@software{jax2018github,
  author  = {Bradbury, James and Frostig, Roy and Hawkins, Peter and Johnson, Matthew James and Leary, Chris and Maclaurin, Dougal and Necula, George and Paszke, Adam and VanderPlas, Jake and Wanderman-Milne, Skye and Zhang, Qiao},
  title   = {{JAX}: composable transformations of {Python}+{NumPy} programs},
  url     = {https://github.com/jax-ml/jax},
  year    = {2018},
}

@software{deepmind2020jax,
  title = {The {D}eep{M}ind {JAX} {E}cosystem},
  author = {DeepMind and Babuschkin, Igor and Baumli, Kate and Bell, Alison and Bhupatiraju, Surya and Bruce, Jake and Buchlovsky, Peter and Budden, David and Cai, Trevor and Clark, Aidan and Danihelka, Ivo and Dedieu, Antoine and Fantacci, Claudio and Godwin, Jonathan and Jones, Chris and Hemsley, Ross and Hennigan, Tom and Hessel, Matteo and Hou, Shaobo and Kapturowski, Steven and Keck, Thomas and Kemaev, Iurii and King, Michael and Kunesch, Markus and Martens, Lena and Merzic, Hamza and Mikulik, Vladimir and Norman, Tamara and Papamakarios, George and Quan, John and Ring, Roman and Ruiz, Francisco and Sanchez, Alvaro and Sartran, Laurent and Schneider, Rosalia and Sezener, Eren and Spencer, Stephen and Srinivasan, Srivatsan and Stanojevi\'{c}, Milo\v{s} and Stokowiec, Wojciech and Wang, Luyu and Zhou, Guangyao and Viola, Fabio},
  url = {https://github.com/google-deepmind},
  year = {2020},
}

@article{kidger2021equinox,
  title   = {{Equinox}: neural networks in {JAX} via callable {PyTrees} and filtered transformations},
  author  = {Kidger, Patrick and Garcia, Cristian},
  journal = {arXiv preprint arXiv:2111.00254},
  year    = {2021},
  doi     = {10.48550/arXiv.2111.00254}
}

@article{Raissi2019PINNs,
       author = {{Raissi}, M. and {Perdikaris}, P. and {Karniadakis}, G.~E.},
        title = "{Physics-informed neural networks: A deep learning framework for solving forward and inverse problems involving nonlinear partial differential equations}",
      journal = {Journal of Computational Physics},
         year = 2019,
        month = feb,
       volume = {378},
        pages = {686--707},
          doi = {10.1016/j.jcp.2018.10.045},
       adsurl = {https://ui.adsabs.harvard.edu/abs/2019JCoPh.378..686R}
}

@article{Bangi2022PINNs,
title = {Physics-informed neural networks for hybrid modeling of lab-scale batch fermentation for β-carotene production using {Saccharomyces cerevisiae}},
journal = {Chemical Engineering Research and Design},
volume = {179},
pages = {415--423},
year = {2022},
issn = {0263-8762},
doi = {10.1016/j.cherd.2022.01.041},
url = {https://www.sciencedirect.com/science/article/pii/S0263876222000491},
author = {Mohammed Saad Faizan Bangi and Katy Kao and Joseph Sang-Il Kwon}
}

@article{Narayanan2022Hybrid,
    author = {Narayanan, Harini and Luna, Martin and Sokolov, Michael and Butté, Alessandro and Morbidelli, Massimo},
    title = {Hybrid Models Based on Machine Learning and an Increasing
Degree of Process Knowledge: Application to Cell Culture Processes},
    journal = {Industrial \& Engineering Chemistry Research},
    volume = {61},
    number = {25},
    pages = {8658--8672},
    year = {2022},
    month = jun,
    issn = {0888-5885},
    doi = {10.1021/acs.iecr.1c04507},
    url = {https://doi.org/10.1021/acs.iecr.1c04507},
    eprint = {https://pubs.acs.org/iecred/article-pdf/61/25/8658/9185213/ie1c04507.pdf},
}

@article{Xiao2023PowerSystems,
   title={Feasibility Study of Neural {ODE} and {DAE} Modules for Power System Dynamic Component Modeling},
   volume={38},
   ISSN={1558-0679},
   url={http://dx.doi.org/10.1109/TPWRS.2022.3194570},
   DOI={10.1109/tpwrs.2022.3194570},
   number={3},
   journal={IEEE Transactions on Power Systems},
   publisher={Institute of Electrical and Electronics Engineers (IEEE)},
   author={Xiao, Tannan and Chen, Ying and Huang, Shaowei and He, Tirui and Guan, Huizhe},
   year={2023},
   month=May, pages={2666--2678} }

@article{Huang2025Wastewater,
title = {Training stiff neural ordinary differential equations in data-driven wastewater process modelling},
journal = {Journal of Environmental Management},
volume = {373},
pages = {123870},
year = {2025},
issn = {0301-4797},
doi = {10.1016/j.jenvman.2024.123870},
url = {https://www.sciencedirect.com/science/article/pii/S030147972403857X},
author = {Xiangjun Huang and Kyriakos Kandris and Evina Katsou}
}

@article{scikit-learn,
  title={Scikit-learn: Machine Learning in {P}ython},
  author={Pedregosa, F. and Varoquaux, G. and Gramfort, A. and Michel, V.
          and Thirion, B. and Grisel, O. and Blondel, M. and Prettenhofer, P.
          and Weiss, R. and Dubourg, V. and Vanderplas, J. and Passos, A. and
          Cournapeau, D. and Brucher, M. and Perrot, M. and Duchesnay, E.},
  journal={Journal of Machine Learning Research},
  volume={12},
  pages={2825--2830},
  year={2011},
  doi={10.48550/arXiv.1201.0490}
}

@article{SparkMLlib,
author = {Meng, Xiangrui and Bradley, Joseph and Yavuz, Burak and Sparks, Evan and Venkataraman, Shivaram and Liu, Davies and Freeman, Jeremy and Tsai, DB and Amde, Manish and Owen, Sean and Xin, Doris and Xin, Reynold and Franklin, Michael J. and Zadeh, Reza and Zaharia, Matei and Talwalkar, Ameet},
title = {{MLlib}: Machine Learning in {Apache Spark}},
year = {2016},
issue_date = {January 2016},
publisher = {JMLR.org},
volume = {17},
number = {1},
issn = {1532-4435},
journal = {Journal of Machine Learning Research},
month = jan,
pages = {1235--1241},
numpages = {7},
doi = {10.48550/arXiv.1505.06807}
}

@misc{kitchin2026pounce,
  author       = {Kitchin, John R.},
  title        = {{POUNCE}: A pure-{Rust} port of the {Ipopt} interior-point {NLP} solver},
  year         = {2026},
  publisher    = {GitHub},
  url          = {https://github.com/jkitchin/pounce},
  doi          = {10.5281/zenodo.21537291}
}

@misc{kitchin2026feral,
  author       = {Kitchin, John R.},
  title        = {{FERAL}: A pure-{Rust} sparse symmetric indefinite linear solver with certified inertia counts},
  year         = {2026},
  publisher    = {GitHub},
  url          = {https://github.com/jkitchin/feral},
  doi          = {10.5281/zenodo.20162687}
}

@inproceedings{koch2024operator,
  title   = {Learning Neural Differential Algebraic Equations via Operator Splitting},
  author  = {Koch, James and Shapiro, Madelyn and Sharma, Himanshu and
             Vrabie, Draguna and Drgo{\v{n}}a, J{\'a}n},
  booktitle = {2025 IEEE 64th Conference on Decision and Control (CDC)},
  pages   = {2077--2084},
  year    = {2025},
  doi     = {10.1109/CDC57313.2025.11312239},
  note    = {Preprint: arXiv:2403.12938}
}

@inproceedings{white2023stabilized,
  title     = {Stabilized Neural Differential Equations for Learning Dynamics
               with Explicit Constraints},
  author    = {White, Alistair and Kilbertus, Niki and Gelbrecht, Maximilian and
               Boers, Niklas},
  booktitle = {Advances in Neural Information Processing Systems},
  volume    = {36},
  pages     = {12929--12950},
  year      = {2023},
  doi       = {10.48550/arXiv.2306.09739}
}

@article{moya2022daepinn,
  title   = {{DAE-PINN}: a physics-informed neural network model for simulating
             differential algebraic equations with application to power networks},
  author  = {Moya, Christian and Lin, Guang},
  journal = {Neural Computing and Applications},
  volume  = {35},
  number  = {5},
  pages   = {3789--3804},
  year    = {2022},
  doi     = {10.1007/s00521-022-07886-y}
}

@article{kim2021stiff,
  title   = {Stiff neural ordinary differential equations},
  author  = {Kim, Suyong and Ji, Weiqi and Deng, Sili and Ma, Yingbo and
             Rackauckas, Christopher},
  journal = {Chaos: An Interdisciplinary Journal of Nonlinear Science},
  volume  = {31},
  number  = {9},
  pages   = {093122},
  year    = {2021},
  doi     = {10.1063/5.0060697}
}

@article{rackauckas2019diffeqflux,
  title   = {{DiffEqFlux.jl} -- A {Julia} Library for Neural Differential Equations},
  author  = {Rackauckas, Christopher and Innes, Mike and Ma, Yingbo and
             Bettencourt, Jesse and White, Lyndon and Dixit, Vaibhav},
  journal = {arXiv preprint arXiv:1902.02376},
  year    = {2019},
  doi     = {10.48550/arXiv.1902.02376}
}

@phdthesis{kidger2022neuralde,
  title  = {On Neural Differential Equations},
  author = {Kidger, Patrick},
  school = {University of Oxford},
  year   = {2022},
  doi    = {10.48550/arXiv.2202.02435},
  url    = {https://doi.org/10.48550/arXiv.2202.02435},
  note   = {Introduces the {Diffrax} library}
}

@article{ceccon2022omlt,
  title   = {{OMLT}: Optimization \& Machine Learning Toolkit},
  author  = {Ceccon, Francesco and Jalving, Jordan and Haddad, Joshua and
             Thebelt, Alexander and Tsay, Calvin and Laird, Carl D. and
             Misener, Ruth},
  journal = {Journal of Machine Learning Research},
  volume  = {23},
  number  = {349},
  pages   = {1--8},
  year    = {2022},
  doi     = {10.48550/arXiv.2202.02414}
}

@article{herreraruiz2025hybrid,
  title   = {Hybrid Modeling for Bioprocesses: Architectures, Applications,
             and Perspectives},
  author  = {Herrera-Ruiz, Juan Federico and Fontalvo, Javier and
             Prado-Rubio, Oscar Andr{\'e}s},
  journal = {Engineering Reports},
  volume  = {7},
  number  = {12},
  year    = {2025},
  doi     = {10.1002/eng2.70502}
}

@article{mahanty2023hybrid,
  title   = {Hybrid modeling in bioprocess dynamics: Structural variabilities,
             implementation strategies, and practical challenges},
  author  = {Mahanty, Biswanath},
  journal = {Biotechnology and Bioengineering},
  volume  = {120},
  number  = {8},
  pages   = {2072--2091},
  year    = {2023},
  doi     = {10.1002/bit.28503}
}

@article{vonstosch2014hybrid,
  title   = {Hybrid semi-parametric modeling in process systems engineering:
             Past, present and future},
  author  = {von Stosch, Moritz and Oliveira, Rui and Peres, Joana and
             Feyo de Azevedo, Sebasti{\~a}o},
  journal = {Computers \& Chemical Engineering},
  volume  = {60},
  pages   = {86--101},
  year    = {2014},
  doi     = {10.1016/j.compchemeng.2013.08.008}
}

@article{psichogios1992hybrid,
  title   = {A hybrid neural network-first principles approach to process modeling},
  author  = {Psichogios, Dimitris C. and Ungar, Lyle H.},
  journal = {AIChE Journal},
  volume  = {38},
  number  = {10},
  pages   = {1499--1511},
  year    = {1992},
  doi     = {10.1002/aic.690381003}
}

@article{thompson1994modeling,
author = {Thompson, Michael L. and Kramer, Mark A.},
title = {Modeling chemical processes using prior knowledge and neural networks},
journal = {AIChE Journal},
volume = {40},
number = {8},
pages = {1328--1340},
doi = {10.1002/aic.690400806},
url = {https://aiche.onlinelibrary.wiley.com/doi/abs/10.1002/aic.690400806},
eprint = {https://aiche.onlinelibrary.wiley.com/doi/pdf/10.1002/aic.690400806},
year = {1994}
}

@article{rodriguez2023pynumero,
author = {Rodriguez, Jose S. and Parker, Robert B. and Laird, Carl D. and Nicholson, Bethany L. and Siirola, John D. and Bynum, Michael L.},
title = {Scalable Parallel Nonlinear Optimization with {PyNumero} and {Parapint}},
year = {2023},
issue_date = {March-April 2023},
publisher = {INFORMS},
address = {Linthicum, MD, USA},
volume = {35},
number = {2},
issn = {1526-5528},
url = {https://doi.org/10.1287/ijoc.2023.1272},
doi = {10.1287/ijoc.2023.1272},
journal = {INFORMS Journal on Computing},
month = mar,
pages = {509--517},
numpages = {9}
}

@article{dalcin2005mpi,
  author    = {Dalcin, Lisandro and Paz, Rodrigo and Storti, Mario},
  title     = {{MPI} for {Python}},
  journal   = {Journal of Parallel and Distributed Computing},
  volume    = {65},
  number    = {9},
  pages     = {1108--1115},
  year      = {2005},
  doi       = {10.1016/j.jpdc.2005.03.010},
  url       = {https://doi.org/10.1016/j.jpdc.2005.03.010}
}

@misc{jax2onnx,
  author = {Enpasos},
  title = {jax2onnx: Export {JAX}, {Flax NNX}, {Flax Linen}, and {Equinox} to {ONNX}},
  year = {2025},
  publisher = {GitHub},
  url = {https://github.com/enpasos/jax2onnx}
}

@misc{tabulate,
  author       = {Sergey Astanin},
  title        = {{tabulate}: Pretty-print tabular data in {Python}},
  year         = {2026},
  publisher    = {GitHub},
  note         = {Version 0.10.0},
  url          = {https://github.com/astanin/python-tabulate}
}

@article{MacchiettoMBDoE2008,
author = {Franceschini, Gaia and Macchietto, Sandro},
year = {2008},
month = oct,
pages = {4846--4872},
title = {Model-based design of experiments for parameter precision: State of the art},
volume = {63},
journal = {Chemical Engineering Science},
doi = {10.1016/j.ces.2007.11.034}
}

@techreport{drgona2023dadaist,
  title        = {Domain Aware Deep-learning Algorithms Integrated with Scientific-computing Technologies ({DADAIST})},
  author       = {Drgona, Jan and Tuor, Aaron and Koch, James and Shapiro, Madelyn and King, Ethan and Vrabie, Draguna},
  institution  = {Pacific Northwest National Laboratory},
  address      = {Richland, WA},
  number       = {PNNL-34895},
  year         = {2023},
  month        = sep,
  note         = {Prepared for the U.S. Department of Energy under Contract DE-AC05-76RL01830},
  doi          = {10.2172/2331469},
  url          = {https://doi.org/10.2172/2331469}
}

@article{Biegler2007,
title = {An overview of simultaneous strategies for dynamic optimization},
journal = {Chemical Engineering and Processing: Process Intensification},
volume = {46},
number = {11},
pages = {1043--1053},
year = {2007},
note = {Special Issue on Process Optimization and Control in Chemical Engineering and Processing},
issn = {0255-2701},
doi = {10.1016/j.cep.2006.06.021},
url = {https://www.sciencedirect.com/science/article/pii/S0255270107001122},
author = {Lorenz T. Biegler}
}

@book{bynum2021pyomo,
  title     = {{Pyomo} -- Optimization Modeling in {Python}},
  author    = {Bynum, Michael L. and Hackebeil, Gabriel A. and Hart, William E. and
               Laird, Carl D. and Nicholson, Bethany L. and Siirola, John D. and
               Watson, Jean-Paul and Woodruff, David L.},
  edition   = {Third},
  series    = {Springer Optimization and Its Applications},
  volume    = {67},
  year      = {2021},
  publisher = {Springer},
  address   = {Cham},
  doi       = {10.1007/978-3-030-68928-5}
}

@article{nicholson2018pyomodae,
  author    = {Nicholson, Bethany and Siirola, John D. and Watson, Jean-Paul and
               Zavala, Victor M. and Biegler, Lorenz T.},
  title     = {{pyomo.dae}: a modeling and automatic discretization framework for
               optimization with differential and algebraic equations},
  journal   = {Mathematical Programming Computation},
  volume    = {10},
  number    = {2},
  year      = {2018},
  pages     = {187--223},
  publisher = {Springer},
  doi       = {10.1007/s12532-017-0127-0}
}

@inproceedings{Lueg2026AIChEDecomposition,
  title     = {A Decomposition Approach for Scalable Training of Hybrid Models via
               Neural Differential-Algebraic Equations},
  author    = {Lueg, Laurens R. and Alves, Victor and Biegler, Lorenz T. and
               Kitchin, John R. and Laird, Carl D.},
  booktitle = {2026 AIChE Annual Meeting},
  publisher = {American Institute of Chemical Engineers},
  address   = {Minneapolis, MN},
  month     = nov,
  year      = {2026},
  note      = {Paper 657b, Session 10C: Data-driven Optimization},
  url       = {https://studio.m-anage.com/aiche/2026/prelim.cgi/Paper/737989}
}

@inproceedings{Alves2026AIChEGlycosylation,
  title     = {A Multiscale, Hybrid Scientific Machine Learning Approach for
               Predicting Monoclonal Antibody Glycosylation in Mammalian Cell Cultures},
  author    = {Alves, Victor and Robinson, Anne S. and Kitchin, John R. and
               Laird, Carl D.},
  booktitle = {2026 AIChE Annual Meeting},
  publisher = {American Institute of Chemical Engineers},
  address   = {Minneapolis, MN},
  month     = nov,
  year      = {2026},
  note      = {Paper 658g, Session 10E: Machine Learning Tools for Pharmaceuticals
               and Bioprocessing II},
  url       = {https://studio.m-anage.com/aiche/2026/prelim.cgi/Paper/737900}
}

\end{document}